\documentclass[letterpaper,10pt,journal,twoside]{IEEEtran}

\usepackage{amsmath,amssymb}
\usepackage{booktabs}
\usepackage{array}
\usepackage{cite}
\usepackage{graphicx}
\usepackage{xcolor}
\usepackage{colortbl}
\usepackage{placeins}
\usepackage{eso-pic}
\usepackage[hidelinks]{hyperref}
\hypersetup{
  pdftitle={One Reeds--Shepp Primitive at a Time: Learning Long-Horizon Closed-Loop Planning},
  pdfauthor={Ibrahim Ibrahim and Wilm Decr\'{e}}
}

\graphicspath{{figures/}}

\title{One Reeds--Shepp Primitive at a Time: Learning Long-Horizon Closed-Loop Planning}
\author{Ibrahim Ibrahim and Wilm Decr\'{e}%
\thanks{This work was supported by Flanders Make through SBO project ARENA
(Agile and Reliable Navigation), and by KU Leuven's Special Research Fund (BOF),
grant STG/25/004 (Advanced programming and control of smart and high-performance
machines, vehicles, and robotic systems).}%
\thanks{The authors are with the MECO and Robotics Research Groups, Department of Mechanical
Engineering, KU Leuven, Leuven, Belgium, and Flanders Make@KU Leuven
(e-mail: ibrahim.ibrahim@kuleuven.be, wilm.decre@kuleuven.be).}%
\thanks{The video and benchmark dataset accompany the RA-L article.}%
}

\begin{document}
\AddToShipoutPictureFG*{%
  \AtTextLowerLeft{%
    \raisebox{-30pt}{\parbox[b]{\textwidth}{\footnotesize
\copyright\ 2026 IEEE. Personal use of this material is permitted. Permission from IEEE must be
obtained for all other uses, in any current or future media, including
reprinting/republishing this material for advertising or promotional purposes,
creating new collective works, for resale or redistribution to servers or lists,
or reuse of any copyrighted component of this work in other works.}}%
  }%
}

\maketitle

\begin{abstract}
	On a known occupancy map, a car-like robot must reach its goal without
	collision while respecting a minimum turning radius. Tight spaces demand fine
	control of straight lengths and turn angles in forward and reverse.
	We propose RS-MoE, a closed-loop policy that predicts one complete
	Reeds--Shepp primitive per decision, parameterized by maneuver type,
	direction, and magnitude. Each decoded primitive is kinematically admissible
	by construction, and geometric masking restricts selection to collision-free
	magnitudes. Coarse-to-fine bins let the policy assign probability over a broad range
	of straight lengths and turn angles at fine geometric resolution. The maneuver type routes
	magnitude prediction to the straight or shared-turn expert. The policy
	combines global guidance with local clearance. Both observations and actions
	are scaled by the minimum turning radius. Behavior cloning and dataset aggregation provide
	supervised training, followed by proximal policy optimization on the policy's
	own closed-loop rollouts. Across three independently trained policies,
	RS-MoE achieves 99.80\% mean success on 9,218 held-out test scenarios with
	varying map dimensions and turning radii, compared with 81.37\% for RRT* with
	a 10-second search budget. Mean success reaches 99.99\% on a separate
	50,000-scenario fixed-radius benchmark, compared with 92.44\% for Hybrid A*
	with a 10-second search budget. Without retraining, the same policies transfer
	to map families absent from training and to worlds larger and grids finer
	than those used in training. These results
	support complete Reeds--Shepp primitives as an effective learned action
	representation for long-horizon closed-loop planning.
\end{abstract}

\begin{IEEEkeywords}
	Integrated planning and learning, nonholonomic motion planning,
	reinforcement learning.
\end{IEEEkeywords}

\section{Introduction}
\label{sec:introduction}

\begin{figure}[t]
	\centering
	\begingroup
	\setlength{\arrayrulewidth}{0.25pt}
	\arrayrulecolor{black!40}
	\begin{tabular}{@{\hspace{0.005\columnwidth}}c@{\hspace{0.005\columnwidth}}|@{\hspace{0.005\columnwidth}}c@{\hspace{0.005\columnwidth}}}
		\raisebox{0pt}[\dimexpr\height+1pt\relax]{\includegraphics[width=0.48\columnwidth]{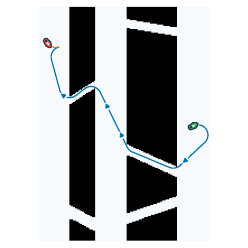}} &
		\raisebox{0pt}[\dimexpr\height+1pt\relax]{\includegraphics[width=0.48\columnwidth]{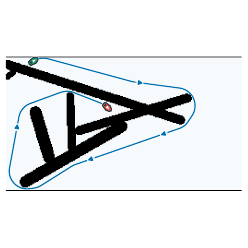}}   \\
		{\scriptsize (a) $153\!\times\!209$, $R=9.08$}                                                                &
		{\scriptsize (b) $256\!\times\!146$, $R=19.37$}                                                                 \\[1pt]
		\hline
		\raisebox{0pt}[\dimexpr\height+1pt\relax]{\includegraphics[width=0.48\columnwidth]{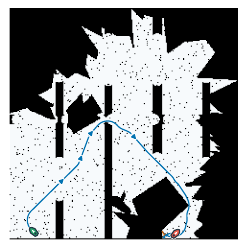}} &
		\raisebox{0pt}[\dimexpr\height+1pt\relax]{\includegraphics[width=0.48\columnwidth]{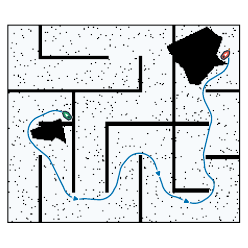}}   \\
		{\scriptsize (c) $238\!\times\!241$, $R=13.61$}                                                               &
		{\scriptsize (d) $446\!\times\!380$, $R=31.27$}                                                                 \\[1pt]
	\end{tabular}%
	\arrayrulecolor{black}%
	\endgroup
	\caption{RS-MoE motion sequences across four geometrically complex maps.
		(a) Oblique barriers forming slanted passages.
		(b) Long angled barriers with narrow boundary gaps.
		(c) Irregular nonconvex obstacles and spiked boundaries creating narrow
		passages under dense salt-and-pepper map corruption.
		(d) Rectilinear maze corridors with nonconvex obstacles and map corruption.
		Black cells are occupied, including noise dots in (c) and (d).
		Solid blue and dashed orange curves show forward and reverse motion,
		with arrows indicating travel direction. Green and coral cars mark start
		and goal poses and headings. All panels use the same trained policy and
		include the final collision-checked goal connection. Panel dimensions
		and minimum turning radii $R$ are in grid cells.}
	\label{fig:rollouts}
\end{figure}

\IEEEPARstart{P}{lanning} through clutter is demanding for a car-like robot
because obstacle avoidance is coupled with the robot's nonholonomic constraints.
Given a complete occupancy map, start and goal poses, and a minimum turning
radius, the robot must reach the goal position and heading without collision. Tight passages can require repeated changes between
forward and reverse motion, combining longer straight or turning motions for
progress with short, precise corrections near obstacles. Reeds--Shepp steering
constructs such motions from straight segments and maximum-curvature arcs
executed forward or in reverse~\cite{Reeds1990}. We call each segment or arc a
Reeds--Shepp primitive. Fig.~\ref{fig:rollouts} shows representative sequences
across complex maps, and the accompanying video includes eight animated
rollouts spanning further layouts and map corruptions. These
examples sharpen a question for learned planning: what should the policy
predict at each decision?

The output representation determines whether the policy itself specifies a
complete motion or leaves kinematic enforcement to a later stage. Some planners
predict intermediate states that a separate steering function later
connects~\cite{qureshi2021motion,johnson2020dynamically}. Banzhaf et al.~\cite{Banzhaf2019PredictPoses} predict a distribution over
vehicle poses to guide sampling in a motion planner. Schneider et al.\
instead let the policy select an allowed maneuver from a precomputed
motion-primitive automaton~\cite{schneider2024motion}. Each maneuver yields a
complete motion consistent with the vehicle model but fixed in advance.
\mbox{The resulting design question} is how a policy can
select and parameterize one complete Reeds--Shepp primitive at each
decision.

Complete primitives still require the policy to represent their straight
lengths and turn angles for both substantial progress and small corrections.
In expert demonstrations from a classical planner, high-resolution linear
binning and Gaussian mixture models (GMMs) fit these magnitude distributions
more closely than Normal and Beta distributions. This comparison motivates
broad magnitude coverage with fine geometric resolution.

RS-MoE acts directly in a structured Reeds--Shepp action space that combines
complete primitive selection with fine magnitude control. Each action specifies
a maneuver type (straight, left, or right), a direction (forward or reverse),
and a magnitude (straight length or turn angle). With coarse-to-fine prediction, a magnitude bin selects an interval and a
residual bin refines the magnitude within it. A deterministic decoder maps these
factors to one straight segment or maximum-curvature arc at the specified
turning radius. The maneuver type hard-routes magnitude prediction to a straight
expert or a shared turn expert for left and right turns. This maneuver-gated mixture-of-experts (MoE) structure gives
RS-MoE its name. By masking magnitudes beyond each maneuver's collision-free
extent, each policy decision fully parameterizes one kinematically
admissible, collision-free primitive.

A kinematically admissible primitive does not by itself guide the robot to a
distant goal. RS-MoE therefore operates in closed loop, constructing a robot-centered observation after each accepted primitive. For
each decision, the policy combines two complementary map signals. The
obstacle-distance field encodes an estimate of signed distance to obstacle
boundaries for local clearance.
In contrast, the distance-to-go field, computed by fast marching on the
two-dimensional free-space grid, approximates shortest-path distance around
obstacles for global guidance~\cite{Sethian1996Marching}. It omits
heading, turning radius, and motion direction and is therefore not a
nonholonomic distance. Radius-scaled actions and observations
allow the same policy to operate across different turning radii and
occupancy-grid resolutions.

Behavior cloning (BC) first trains the policy on individual expert decisions.
Dataset aggregation (DAgger) adds expert action labels at states visited by
the policy~\cite{Ross2011DAgger}. Proximal policy optimization (PPO) then refines
the policy using rewards from its own closed-loop
rollouts~\cite{schulman2017proximal}.

We hypothesize that a policy trained to select and parameterize one
collision-free Reeds--Shepp primitive per decision can achieve higher
success rates in clutter than the tested classical search planners while
keeping online planning times short and yielding lower path costs on
scenarios solved by both methods.
We compare three independently trained RS-MoE policies with Nav2 SMAC
Hybrid A*, state-lattice search, RRT*, and AIT* at multiple search budgets
on 9,218 held-out test scenarios with varying map dimensions and turning
radii. The Hybrid A* comparison extends to a separate benchmark of
50,000 scenarios on 200 maps at a fixed 10-cell turning radius.
For the neural comparison, we test RS-MoE and HOPE~\cite{Jiang2025HOPEAR}
on 384 development scenarios.
Further experiments examine action representation, expert routing, training
stages, and generalization, assessing success and path cost separately.

The paper makes two contributions. First, it introduces RS-MoE, a closed-loop
planner that integrates learned maneuver and magnitude selection with
deterministic Reeds--Shepp decoding and geometric action masking. The
maneuver-gated policy combines global guidance with local clearance to select
one kinematically admissible, collision-free primitive at each decision.
Second, it provides an empirical assessment of magnitude modeling, expert
routing, training-stage tradeoffs, and generalization across map families,
world sizes, and occupancy-grid resolutions.

\section{Related Work}
\label{sec:related}

Classical planners incorporate car kinematics through steering, search, or distance-to-go computation.
Reeds--Shepp steering computes a shortest path in free space between specified
poses for a curvature-bounded car that moves forward and
reverse~\cite{Reeds1990,ibrahim2025accelerated}. These free-space paths require collision checking before use~\cite{Dolgov2008PracticalST}. Hybrid $A^\ast$ and state lattices incorporate
kinematics during search by expanding kinematically admissible trajectory
segments in pose space~\cite{Dolgov2008PracticalST,Pivtoraiko2007OptimalS}.
Nav2 SMAC provides open-source implementations of both search
methods~\cite{macenski2024smac}. Anisotropic fast marching uses a metric that
accounts for motion direction and curvature to compute a distance-to-go value
for each position and heading~\cite{Mirebeau2018fast,Duits2017ReedsShepp}.
RS-MoE uses a two-dimensional distance-to-go
field~\cite{Sethian1996Marching} as a global guidance signal, with one value
per map cell and no heading discretization. Its Reeds--Shepp decoder and
geometric action masks enforce kinematic admissibility and collision avoidance. Learned planners additionally differ in what their networks predict
and how those outputs support planning, as summarized in Table~\ref{tab:method_positioning}.

Huh et al.\ generate a continuous cost-to-go function over robot configurations
and use its gradient to obtain trajectories~\cite{huh2020costtogo}. For grid
planning, Value Iteration Networks embed differentiable value
iteration over discrete moves, which do not themselves specify
curvature-bounded car motion~\cite{tamar2016value}. Dynamic MPNet connects its predicted states using separate Dubins
steering and collision checks~\cite{johnson2020dynamically}. In DiTree, a diffusion
policy samples actions that a sampling-based planner propagates to expand its
search tree~\cite{hassidof2025train}. Schneider
et al.\ instead use a finite library of stored continuous-time motion primitives
as the action space of deep Q-learning
(DQL)~\cite{schneider2024motion}.

DQL with motion primitives is closely related because its learned
policy also selects one model-admissible motion step at a time. Its action
space is the finite set of maneuvers in a precomputed motion-primitive
automaton. At each step, the policy selects a maneuver allowed from the current
trim, and the environment executes its fixed trajectory followed by the
corresponding fixed-duration trim. RS-MoE~instead predicts maneuver type, forward or reverse direction, magnitude bin,
and residual bin. Its deterministic decoder turns these factors into one
Reeds--Shepp straight segment or maximum-curvature arc with a policy-selected
length or turn angle. Geometric masks restrict magnitudes to each maneuver's collision-free extent.
The learned policy selects the intervening motion sequence, with a
collision-checked Reeds--Shepp connection completing the path to the goal
when available.

\begin{table}[t]
	\centering
	\caption{Learned outputs and geometric planning roles of representative methods.}
	\label{tab:method_positioning}
	\footnotesize
	\setlength{\tabcolsep}{2pt}
	\renewcommand{\arraystretch}{1.08}
	\begin{tabular}{@{}
		>{\raggedright\arraybackslash}p{0.23\columnwidth}
		>{\raggedright\arraybackslash}p{0.21\columnwidth}
		>{\raggedright\arraybackslash}p{0.29\columnwidth}
		>{\raggedright\arraybackslash}p{0.21\columnwidth}@{}}
		\toprule
		Method & Learned output                                           & Motion construction & Online role \\
		\midrule
		Classical search/lattice planners~\cite{Dolgov2008PracticalST,Pivtoraiko2007OptimalS,macenski2024smac}
		       & None
		       & Model-based expansion or steering, with collision checks
		       & Search for a motion sequence                                                                 \\
		\addlinespace[2pt]
		Banzhaf et al.~\cite{Banzhaf2019PredictPoses}
		       & Pose-sampling distribution
		       & Curvature-constrained steering in BiRRT*
		       & Guide sampling-based search                                                                  \\
		\addlinespace[2pt]
		MPNet / Dynamic MPNet~\cite{qureshi2021motion,johnson2020dynamically}
		       & Intermediate states
		       & Local steering and collision checks
		       & Construct and repair a proposed path                                                         \\
		\addlinespace[2pt]
		HOPE / RL-OGM-Parking~\cite{Jiang2025HOPEAR,Wang2025RLOGMParking}
		       & Velocity and steering angle
		       & Vehicle model and action masking
		       & Closed-loop control selection                                                                \\
		\addlinespace[2pt]
		Motion-primitive DQL~\cite{schneider2024motion}
		       & Maneuver index
		       & Precomputed model-admissible primitives
		       & Closed-loop primitive selection                                                              \\
		\addlinespace[2pt]
		\textbf{RS-MoE}
		       & Primitive type, direction, and magnitude
		       & RS decoding and geometric action masks
		       & Closed-loop primitive selection                                                              \\
		\bottomrule
	\end{tabular}
	\par\smallskip
	\parbox{\columnwidth}{\footnotesize
		HOPE, RL-OGM-Parking, and RS-MoE additionally use a collision-checked
		Reeds--Shepp connection to complete the path to the goal.}
\end{table}

We use HOPE as the neural comparison because it
shares car-like motion, action masking, and a Reeds--Shepp goal connection.
Other cited neural methods provide comparisons of learned outputs and planning
roles, but are not reproduced as experimental baselines.

\section{Structured Reeds--Shepp Action Space}
\label{sec:structured_actions}

\subsection{Planning Setting and Primitive Semantics}
\label{sec:primitive_action}

Let $q=(x,y,\theta)$ denote the robot pose and $R>0$ its minimum turning
radius. Under the classical
Reeds--Shepp model~\cite{Reeds1990}, forward and reverse motion obey
\begin{equation}
	\begin{aligned}
		\dot{x}      & =v\cos\theta, & \dot{y} & =v\sin\theta, \\
		\dot{\theta} & =v\kappa,     &
		|\kappa|     & \leq 1/R,
	\end{aligned}
	\label{eq:rs_model}
\end{equation}
where $v$ is the signed speed and $\kappa$ is the curvature. The sign of $v$
selects forward or reverse motion, while the bound on $\kappa$ enforces the
turning radius. This classical model defines the geometry from which each
policy action is constructed.

For each decision, we restrict $\kappa$ to $\{-1/R,0,1/R\}$, selecting a right
turn, straight motion, or left turn. Combined with forward and reverse
direction, these maneuvers give six primitive choices. We describe one
primitive's geometry by the semantic action $\bar{a}=(m,d,\rho)$. The maneuver type
$m\in\{\mathrm{S},\mathrm{L},\mathrm{R}\}$ selects straight, left, or right.
The direction $d\in\{\mathrm{F},\mathrm{B}\}$ selects forward or reverse, and
the radius-normalized magnitude $\rho$ specifies traveled distance in units
of $R$. A straight therefore has length $R\rho$, while a turn has angle
$\rho$ radians and is executed at radius $R$. The implemented ranges
$[\rho_m^{\min},\rho_m^{\max}]$ are $[0.02,24]$ for straights and
$[0.005,\pi]$ for turns. Thus, $(m,d)$ identifies one of the six
primitives, while $\rho$ sets its straight length or turn angle. The remaining
question is how the policy should represent $\rho$.

\subsection{Empirical Structure of Primitive Magnitudes}
\label{sec:magnitude_evidence}

From the expert training demonstrations, we extract straight lengths and
turn angles and normalize them to $[0,1]$ by $24R$ and $\pi$, respectively.
These empirical distributions aggregate magnitudes without conditioning on
policy observations. Straight lengths span a broad range, while turn angles
concentrate near $90^\circ$, producing a step in their empirical cumulative
distribution.

We measure fit with the Wasserstein-1 distance, the area between the empirical
and fitted cumulative distributions. For each primitive category, we fit Normal
and Beta distributions, linear-bin models, and GMMs to the same random subset
of 50,000 training magnitudes. Table~\ref{tab:magnitude_evidence} reports distances
evaluated on separate demonstrations not used for fitting.

\begin{table}[t]
	\centering
	\caption{Wasserstein-1 distance ($\times 10^{-3}$) for normalized expert
		magnitudes on demonstrations excluded from fitting.
		GMM-50 uses 50 components. Lower is better.
		These compare fits, not trained policies.}
	\label{tab:magnitude_evidence}
	\footnotesize
	\setlength{\tabcolsep}{3pt}
	\begin{tabular}{@{}lrrrr@{}}
		\toprule
		Primitive & Normal & Beta   & 256-bin & GMM-50 \\
		\midrule
		Straight  & 59.106 & 22.165 & 6.723   & 6.733  \\
		Turn      & 45.581 & 16.996 & 2.060   & 1.973  \\
		\bottomrule
	\end{tabular}
\end{table}

Normal and Beta fits miss the turn-angle step, whereas the representative
256-bin and GMM-50 fits are closer for both magnitude types. This ordering
also holds after excluding the final goal-connection primitives.

Because the bin and mixture fits have comparable errors, we choose binning
for its fixed, ordered intervals that map directly to categorical action
factors and support masking by each maneuver's collision-free extent.
A GMM can condition its mixture weights on the observation, with component
parameters either fixed or predicted by the policy. Coarse-to-fine magnitude bins select intervals and
residual bins refine magnitudes within them, supporting longer progress motions
and small geometric corrections. Section~\ref{sec:representation_routing}
assesses planning performance through discrete and continuous policy comparisons.

\subsection{Coarse-to-Fine Action Factorization}
\label{sec:action_factorization}

The magnitude decoder uses $K$ coarse bins and $J$ fine bins within each
coarse bin. Straight magnitudes are logarithmically spaced to provide fine
resolution for short corrections while covering a wide length range. Turn
angles are uniformly spaced. For indices $k=0,\ldots,K-1$ and
$j=0,\ldots,J-1$, define the normalized bin midpoint $z=z(k,j)$.
The decoded magnitude is
\begin{equation}
	\begin{aligned}
		z(k,j)      & = \frac{k+(j+\tfrac{1}{2})/J}{K}, \\
		\rho(m,k,j) & =
		\begin{cases}
			\rho_m^{\min}\bigl(\rho_m^{\max}/\rho_m^{\min}\bigr)^z,
			 & m=\mathrm{S},                  \\
			\rho_m^{\min}+(\rho_m^{\max}-\rho_m^{\min})z,
			 & m\in\{\mathrm{L},\mathrm{R}\}.
		\end{cases}
	\end{aligned}
	\label{eq:magnitude_decode}
\end{equation}
The policy uses $K=J=32$, yielding $KJ=1024$ magnitude levels for each
primitive choice. Adjacent straight-length levels have a constant ratio
of approximately $1.00695$, while turn angles have a spacing of
$3.06\times10^{-3}$ rad ($0.1755^\circ$). Maneuver type and direction are
selected jointly through
$u\in\{\mathrm{S}^{+},\mathrm{S}^{-},\mathrm{L}^{+},\mathrm{L}^{-},
	\mathrm{R}^{+},\mathrm{R}^{-}\}$, where $+$ and $-$ denote forward and
reverse motion. The categorical action is therefore $a=(u,k,j)$, with
$6\cdot32\cdot32=6144$ possible combinations before geometric masking.
The policy models this tuple conditionally rather than as one flat
$6144$-class output, and the decoder maps each selected tuple
deterministically to the semantic action $\bar{a}=(m,d,\rho)$.

Given the current policy observation $o$, defined in
Section~\ref{sec:policy}, the three-component action has the conditional
factorization
\begin{equation}
	\pi(a\mid o)=
	\pi(u\mid o)\,
	\pi(k\mid o,u)\,
	\pi(j\mid o,u,k).
	\label{eq:policy_factorization}
\end{equation}
Categorical distributions parameterized by logits realize each factor.
A six-way head jointly selects maneuver type and direction through $u$.
The selected maneuver routes magnitude prediction to a straight expert
or a shared turn expert for left and right. Each expert produces $K$
coarse-bin logits conditioned on $(o,u)$ and $J$ fine-bin logits
conditioned on $(o,u,k)$. Geometric feasibility masks are applied at
each stage.
The policy thus shares structure across action tuples. The factorization
and expert routing are design choices assessed in
Section~\ref{sec:representation_routing}.

Each policy decision produces one action tuple and therefore one
primitive, not a complete action sequence. The decoder in \eqref{eq:magnitude_decode} constructs a kinematically
admissible primitive under the Reeds--Shepp model in \eqref{eq:rs_model}. Geometric masks restrict its magnitude to the maneuver's
collision-free extent under the point-robot occupancy-grid model.
The representation thus enforces local motion feasibility, while reaching the
goal depends on the sequence selected by the closed-loop policy.

\section{Closed-Loop Policy and Training}
\label{sec:policy}

\subsection{Policy Observation and Closed-Loop Execution}
\label{sec:policy_observation}

At each decision, the policy uses two map-derived fields.
The obstacle-distance field $D$, computed by a distance transform,
encodes an estimate of signed distance to obstacle boundaries for local clearance.
The goal-conditioned distance-to-go field $T_g$, computed over free
cells from the goal position using the fast marching method
(FMM)~\cite{Sethian1996Marching}, approximates free-space path length,
including obstacle detours, for global guidance.
Guidance-crop pixels encode their distance-to-go minus the robot's
current distance-to-go. Both guidance and clearance crops are normalized by $R$.
Computed on the two-dimensional position grid, $T_g$ omits heading,
turning radius, and forward/reverse motion, so it provides guidance
rather than a nonholonomic distance. For a fixed map and goal,
both fields remain unchanged throughout an episode, while their
robot-centered crops vary with $q_t$.

The policy receives a robot-centered observation $o_t$ constructed at the
current pose $q_t$. Two $64\times64$ crops cover neighborhoods extending
$3.2R$ and $12.8R$ from the robot along each axis, with the horizontal
crop axis aligned with the robot heading. The fine crop is foveated,
with spatial spacing increasing geometrically from $0.03R$ at its center
to approximately $0.23R$ near its edges, preserving fine detail near the
robot while covering the surrounding neighborhood. The coarse crop uses
uniform spatial spacing of $0.4R$. Centering and heading alignment standardize
the robot's
location and forward direction for the policy while preserving the
relative arrangement of nearby obstacles and goal guidance. Each of the two crops contains five channels: clearance and relative
distance-to-go, both normalized by $R$, the two robot-frame components
of the field's unit descent direction, and a binary indicator of
whether each pixel lies inside the map. After normalization, clearance
is clipped to $[-1,3]$ and $[-1,12]$ for the fine and coarse crops,
respectively. Relative distance-to-go is clipped to $[-3.2,3.2]$ and
$[-12.8,12.8]$, respectively. The spatial observation therefore has
dimensions $2\times5\times64\times64$. The direction channels indicate
where distance-to-go decreases, without encoding its gradient magnitude.

A 52-dimensional vector complements the spatial inputs. It encodes
the Euclidean distance to the goal, the goal bearing and relative goal
heading, the obstacle-free Reeds--Shepp distance and FMM distance-to-go
and their maximum, and the first maneuver
of the obstacle-free Reeds--Shepp path. Distances use
$\log(1+d/R)$ encoding, while bearing and relative heading use
sine and cosine. Additional entries encode the normalized
collision-free extents for all six maneuver choices and the four most
recently executed primitives, each represented by a six-way one-hot
maneuver encoding and a normalized magnitude. The vector also includes
the logarithm of the turning radius in grid cells and three footprint
parameters, which are zero under the point-robot model. Thus, $q_t$ constructs the crops and
coordinate frame rather than serving as a separate absolute-pose feature.

The deployed policy has 801,222 parameters.
One convolutional encoder~\cite{espeholt2018impala} jointly processes
the two crops stacked along channels.
Its spatial features are concatenated with an embedding of the
normalized vector inputs and fused by a shared residual network.
The shared representation supports joint maneuver and direction selection,
followed by coarse-to-fine magnitude prediction through the selected expert.

The magnitude heads combine the shared observation representation with
learned embeddings of $u$ and, for fine-bin prediction, $k$, realizing
the conditioning in \eqref{eq:policy_factorization}. After masking,
deterministic evaluation selects the highest-probability maneuver,
then the median coarse bin and the median fine bin conditioned on
that coarse choice. The resulting tuple $(u,k,j)$ is mapped by
\eqref{eq:magnitude_decode} to one Reeds--Shepp primitive.

\begin{figure*}[t]
	\centering
	\includegraphics[width=\textwidth]{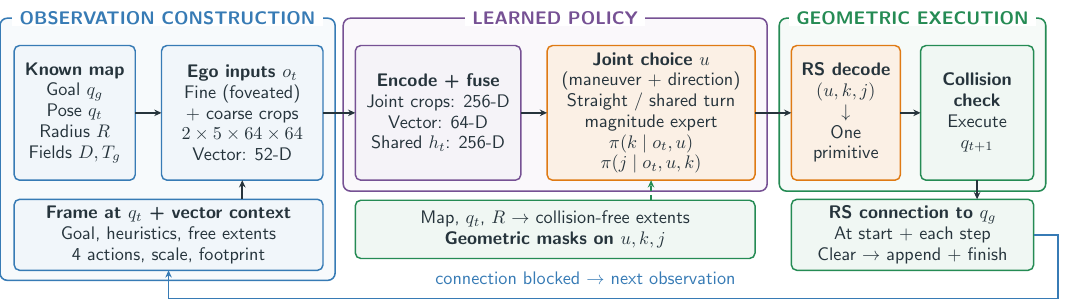}
	\caption{Jointly encoded radius-scaled clearance and guidance crops fuse with vector context
		for joint maneuver and direction selection and routed coarse-to-fine
		magnitude prediction. Each geometrically masked $(u,k,j)$ tuple decodes
		to one Reeds--Shepp primitive, collision-checked before execution.
		The updated pose defines the next observation, and a collision-free
		connection to the full goal pose completes the path.}
	\label{fig:system}
\end{figure*}

Each decoded primitive is collision-checked before execution advances
the pose to $q_{t+1}$. At initialization and after each primitive, the planner collision-checks
the shortest obstacle-free Reeds--Shepp connection from the current pose
to the full goal pose $q_g$.
This connection may contain several primitives.
If collision-free, it is appended to complete the path. Otherwise,
the policy continues with the updated observation and feasibility
masks, provided feasible actions and decision budget remain.
Fig.~\ref{fig:system} summarizes this closed-loop process.

\subsection{Training Recipe}
\label{sec:training_recipe}

Expert demonstrations are generated offline with the same Reeds--Shepp
primitive semantics as the policy. A Reeds--Shepp marching
solver~\cite{ibrahim2026kcm} generates goal-conditioned paths at the
specified turning radius. Demonstration preprocessing removes near-zero
primitives, merges consecutive identical maneuvers, and splits motions
exceeding the action bounds. The paths are replayed and collision-checked under deployment geometry,
with supervised actions recorded until the Reeds--Shepp goal connector
can complete the path without collision. Encoding these expert decisions in the
policy's discrete action space yields 2,767,535 training examples from
360,758 paths and 373,987 development examples from 45,431 paths.

BC trains $\pi$ on expert $(u,k,j)$ labels using
$o_t$ from Section~\ref{sec:policy_observation}. The loss sums
cross-entropies for the conditional distributions in
\eqref{eq:policy_factorization}, with Gaussian smoothing of the
coarse-bin targets ($\sigma=0.75$ bins). Left--right reflection
is applied with probability $0.5$.

During rollout, the policy can depart from expert trajectories and
encounter states absent from the demonstrations. DAgger then runs $\pi$
on training scenarios and
queries the marching solver for action labels at the visited states.
These $(u,k,j)$ examples are combined with the initial demonstrations
and all previous DAgger data. The policy is retrained on the accumulated
dataset using the BC objective.

BC and DAgger train on individual expert-labeled decisions.
PPO then refines $\pi$ without changing the observation $o_t$,
action factorization or primitive decoder. During each rollout,
the policy samples an action tuple, executes its primitive, and
observes the resulting state before selecting the next action.
PPO optimizes discounted return over these multi-step rollouts. A separate critic receives additional Reeds--Shepp
marching distance and heading information during training. A
Kullback--Leibler (KL) penalty discourages divergence from the frozen
DAgger policy, with weight decreasing from $0.1$ to $0$.

Index policy decisions by $t=0,1,\ldots$. Let $L_t^{\mathrm{F}}$ and
$L_t^{\mathrm{B}}$ denote forward and reverse arclengths, and $n_t$
the number of forward--reverse changes incurred at decision $t$,
including any appended goal connection. The motion cost is
\[
	c_t=\frac{L_t^{\mathrm{F}}+2L_t^{\mathrm{B}}}{R}+n_t.
\]
The marching solver instead uses a path-length objective.
The training reward is
\begin{equation}
	\begin{aligned}
		r_t      & = -c_t-\lambda_{\mathrm{dec}}
		+\gamma_t\Phi_{t+1}-\Phi_t,              \\
		\gamma_t & = \gamma^{\rho_t}.
	\end{aligned}
	\label{eq:ppo_reward}
\end{equation}
For the selected primitive of arclength $\ell_t$, $\rho_t=\ell_t/R$,
as in Section~\ref{sec:primitive_action}. PPO uses the transition discount
$\gamma_t=\gamma^{\rho_t}$ with $\gamma=0.99$, so discounting accumulates
with traveled distance. At nonterminal states,
$\Phi_t=-d_{\mathrm{RS}}(q_t,q_g)/R$, where $d_{\mathrm{RS}}$ is the
obstacle-free Reeds--Shepp distance. For a given primitive length, reducing the remaining Reeds--Shepp
distance increases the shaping reward, providing progress feedback
before rollout completion.
The potential is zero after success
or when no feasible action remains. When a training rollout reaches its decision limit, PPO uses the
critic's estimate of the remaining return in its learning target.
The additional penalty $\lambda_{\mathrm{dec}}=0.2$ per policy decision
is excluded from reported path cost.

\section{Evaluation}
\label{sec:evaluation}

How does RS-MoE compare with classical planners and HOPE? How do magnitude
representation and expert routing affect planning performance?
How do BC, DAgger, and PPO affect learning and final planning performance?
How does performance vary with map family, map dimensions, grid
resolution, turning radius, and map corruption?

\subsection{Map Corpora and Scenarios}
\label{sec:evaluation_setup}

The main corpus contains 5,500 procedurally generated occupancy maps
with 128--1,024 cells per side, partitioned into 4,000 training,
500 development, and 1,000 held-out test maps. Its ten families cover
rooms, warehouses, random obstacles, mazes, SLAM-like layouts,
bug traps, pillar forests, parking, corridors, and boundary passages.
The generator independently adds irregular nonconvex obstacles
with 20\% probability and map corruption with 30\% probability.
Corruption includes salt-and-pepper flips, blur, obstacle growth
or shrinkage, and rectangular patches. Rasterization uses $4\times4$
samples per cell, marking a cell occupied if any sample intersects
an obstacle.

Generalization uses 500 maps from unseen families (oblique barriers
and dead ends), 250 larger-world maps with long sides of 100--200$R$
(10--100$R$ in the main corpus), and 250 finer-grid maps with
32--64 cells per $R$ (4--32 in the main corpus).
All three sets are excluded from training.

The fixed-radius benchmark uses 200 procedurally generated $256\times256$ maps,
all excluded from training.

Each scenario specifies a map, start and goal poses, and a minimum
turning radius $R$. For the main corpus and three generalization map sets,
we require collision-free expert paths and reject pairs solved by the goal
connector at initialization. The expert's 100\% success in Table~\ref{tab:main_results} reflects
this inclusion criterion. These scenarios require at least one policy-selected primitive.

We track training progress through periodic policy evaluation on
1,024 development scenarios. We compare policy variants for action
representation, expert routing, and training stages on three additional
development sets:
general (4,096 scenarios), tight (4,098), and narrow (622).
All four sets are drawn from the 500 development maps and share no
scenarios. The general set samples without clearance or passage-width
restrictions, in proportion to each family's share of available scenarios.
The tight set selects scenarios below the tenth percentile in
start clearance, goal clearance, or minimum sampled passage width
along the expert path, all normalized by $R$. The narrow set
requires this width to be below $0.1R$. For tight-set selection, each
tenth-percentile threshold is computed over all scenarios in the
corresponding development or held-out test partition.

The held-out test maps yield 9,218 scenarios in disjoint general,
tight, and narrow sets. We sample 1,024 unseen-family, 1,024 larger-world,
and 1,025 finer-grid scenarios. The fixed-radius benchmark uses
50,000 scenarios on the separate 200-map corpus, with $R=10$ cells
and fractional start and goal poses.

\subsection{Closed-Loop Evaluation}
\label{sec:closed_loop_evaluation}

We evaluate three independently trained RS-MoE policies after
600 PPO updates on the held-out test scenarios, the generalization
scenarios, and the fixed-radius benchmark. All checkpoints are fixed
before these evaluations.

RS-MoE selects actions deterministically under
the point-robot model without footprint inflation. Where an expert
decision count is available, the rollout limit is twice that count
or 256 decisions, whichever is larger. The fixed-radius 50,000-scenario
benchmark uses a fixed limit of 256 decisions. Each decoded primitive
is collision-checked before execution, with occupied cells and the
map exterior treated as obstacles. RS-MoE succeeds when a collision-free
Reeds--Shepp connection completes the path to the full goal pose,
as described in Section~\ref{sec:policy_observation}. Exhausting the
decision budget or having no feasible action remaining counts as failure.

	On the held-out test scenarios, classical baselines are Nav2 SMAC
	Hybrid A*, Nav2 SMAC state-lattice search, and OMPL~\cite{Sucan2012}
implementations of RRT*~\cite{Karaman2011SamplingbasedAO}
and AIT*~\cite{Strub2020AIT},
	each evaluated with search budgets of 0.1, 1, and 10~s.
	The fixed-radius benchmark compares RS-MoE with Hybrid A*.
	Hybrid A* uses a four-times-finer search grid without path smoothing,
	with motion primitives configured to respect the scenario's turning
	radius $R$. RRT* and AIT* use a Reeds--Shepp state space and
	minimize path length.

Returned paths undergo independent continuous collision checks and
start/goal pose checks. Hybrid A* paths retain the searched primitives and complete Reeds--Shepp goal connection, checked against the returned states. RRT*, AIT*, and state-lattice search retain their
returned motion primitives. Endpoint tolerances (position, heading)
are approximately (0.177 cells, $0.625^\circ$) for Hybrid A* and
($10^{-3}$ cells, $10^{-3}$ rad) for RRT* and AIT*.
State-lattice search uses 16 heading directions and tolerances of
(0.002 cells, $2\times10^{-4}$ rad) relative to the requested positions
and quantized headings. Table~\ref{tab:main_results} reports success under the planner-specific
endpoint criteria. Under a separate strict check at both requested poses
($10^{-4}$ cells, $10^{-6}$ rad), the tested Hybrid A* and state-lattice
configurations achieve zero successes on the held-out test scenarios.

Policies and PPO use PyTorch. Final-policy training (BC+DAgger+PPO,
600 updates) takes 3.24--3.50~h per policy on one RTX 5080 (16~GB),
including evaluation but excluding offline demonstration generation and
shared critic pretraining. PPO averages 11.3--11.5~s/update.
Continuous-policy comparisons and their coarse-to-fine control use an
RTX A4000. On the held-out test, both RS-MoE and the classical planners use an
AMD Threadripper PRO 3995WX CPU. RS-MoE times each scenario separately,
including FMM construction, all decisions and
collision/goal-connection checks. Classical times cover each planner's search,
excluding setup and post-search reconstruction/export. All exclude map
loading, obstacle-distance-field preprocessing and independent verification.

We report individual success as $n/N$ (95\% Wilson intervals) and mean
RS-MoE success across three policies. On scenarios solved by both methods,
we compare $R$-normalized path length, path cost
(Section~\ref{sec:training_recipe}), reverse-motion share, and direction changes.
Mean RS-MoE success and paired classical-planner comparisons use 95\%
intervals from 10,000 joint scenario resamples with policies fixed.

\hyperref[tab:main_results]{Table~\ref*{tab:main_results}} reports the held-out test results.
RS-MoE averages 99.80\% success (99.76--99.87\% across three policies),
versus 81.37\% for RRT*, the most successful 10~s search baseline.
On shared successes,
RS-MoE's path cost is 15.87--17.22\% below RRT*'s across the three sets.
Against Hybrid A*, reductions are smaller. The narrow-set interval
runs from 4.55\% lower to 2.80\% higher cost for RS-MoE.
The accompanying benchmark dataset gives per-seed results, additional
metrics, and a script to generate tables at each search budget.

\begin{table*}[!t]\centering
	\caption{Closed-loop comparison (9,218 held-out test scenarios). Search baselines use 10\,s budgets. G/T/N: general (4,096), tight (4,097), narrow (1,025). RS-MoE: three independently trained policies. Brackets: 95\% confidence intervals.}
	\label{tab:main_results}
	\fontsize{8.5}{8.5}\selectfont\setlength{\tabcolsep}{3pt}\renewcommand{\arraystretch}{1.00}

	\begin{tabular*}{\textwidth}{@{\extracolsep{\fill}}lrrrrrr@{}}\multicolumn{7}{c}{\textbf{A. Success and planning time}}\\\toprule
		Planner & \multicolumn{3}{c}{Success (\%)} & \multicolumn{3}{c}{Median recorded time (ms)} \\
		\cmidrule(lr){2-4}\cmidrule(l){5-7}
		& G & T & N & G & T & N \\
		\midrule
		\textcolor[gray]{0.5}{RS marching (expert)} & \textcolor[gray]{0.5}{100.00} & \textcolor[gray]{0.5}{100.00} & \textcolor[gray]{0.5}{100.00} & \textcolor[gray]{0.5}{265.7} & \textcolor[gray]{0.5}{301.6} & \textcolor[gray]{0.5}{566.1} \\
		\textbf{RS-MoE} & \textbf{99.94} [99.87, 99.99] & \textbf{99.76} [99.63, 99.87] & \textbf{99.45} [99.19, 99.71] & 58.3 & 71.3 & 118.2 \\
		Hybrid A* & 76.20 [74.87, 77.48] & 65.63 [64.17, 67.07] & 53.46 [50.40, 56.50] & 105.8 & 312.2 & 1,197.2 \\
		State-lattice & 37.65 [36.17, 39.14] & 29.48 [28.11, 30.90] & 16.98 [14.80, 19.40] & \textbf{8.6} & \textbf{15.0} & \textbf{33.4} \\
		RRT* & 87.70 [86.65, 88.67] & 77.28 [75.97, 78.53] & 72.49 [69.67, 75.13] & 10,040.4 & 10,040.5 & 10,040.6 \\
		AIT* & 85.60 [84.49, 86.64] & 73.03 [71.65, 74.37] & 66.54 [63.59, 69.36] & 10,071.3 & 10,055.3 & 10,042.8 \\
		\bottomrule\end{tabular*}
	\par
	\begin{tabular*}{\textwidth}{@{\extracolsep{\fill}}llrrrr@{}}\multicolumn{6}{c}{\textbf{B. Motion quality on shared successes, RS-MoE / comparator}}\\\toprule
		Comparator & Set & Cost change (\%) & Length / expert & Reverse share (\%) & Direction changes \\
		\midrule
		Hybrid A* & G & $-4.87$ [$-6.71$, $-3.50$] & \textbf{1.02} / 1.03 & \textbf{2.58} / 2.98 & \textbf{1.17} / 2.04 \\
		 & T & $-6.51$ [$-8.02$, $-5.17$] & \textbf{1.02} / 1.03 & \textbf{3.50} / 3.71 & \textbf{1.69} / 2.72 \\
		 & N & $-0.66$ [$-4.55$, $2.80$] & 1.03 / 1.03 & 4.41 / \textbf{3.83} & \textbf{2.38} / 2.79 \\
		\noalign{\vskip 0.875pt{\color{black!40}\hrule height 0.25pt}\vskip 0.875pt}
		State-lattice & G & $-16.34$ [$-18.83$, $-14.44$] & \textbf{1.02} / 1.03 & \textbf{3.83} / 53.02 & \textbf{1.18} / 1.20 \\
		& T & $-14.73$ [$-17.13$, $-12.51$] & \textbf{1.02} / 1.03 & \textbf{6.03} / 47.36 & 1.73 / \textbf{1.39} \\
		& N & $-11.31$ [$-16.33$, $-5.47$] & 1.04 / \textbf{1.02} & \textbf{5.39} / 29.70 & 1.97 / \textbf{1.24} \\
		\noalign{\vskip 0.875pt{\color{black!40}\hrule height 0.25pt}\vskip 0.875pt}
		RRT* & G & $-17.22$ [$-19.37$, $-15.16$] & 1.02 / 1.02 & \textbf{3.05} / 49.37 & \textbf{1.26} / 1.58 \\
		& T & $-15.87$ [$-17.64$, $-14.45$] & \textbf{1.02} / 1.03 & \textbf{4.14} / 48.57 & \textbf{1.83} / 2.08 \\
		& N & $-16.72$ [$-19.45$, $-14.05$] & \textbf{1.05} / 1.07 & \textbf{5.07} / 44.57 & 3.33 / \textbf{2.56} \\
		\noalign{\vskip 0.875pt{\color{black!40}\hrule height 0.25pt}\vskip 0.875pt}
		AIT* & G & $-26.45$ [$-28.27$, $-24.81$] & \textbf{1.02} / 1.06 & \textbf{3.04} / 48.64 & \textbf{1.24} / 4.14 \\
		& T & $-28.22$ [$-29.58$, $-26.85$] & \textbf{1.03} / 1.09 & \textbf{4.31} / 48.35 & \textbf{1.83} / 5.16 \\
		& N & $-34.32$ [$-37.01$, $-31.63$] & \textbf{1.05} / 1.19 & \textbf{5.47} / 47.94 & \textbf{3.30} / 6.41 \\
		\bottomrule\end{tabular*}
	\par\smallskip\noindent\fontsize{8}{8.5}\selectfont Times include recorded failures, planners' own geometric checks, and continued optimization for RRT* and AIT*. RS-MoE uses one GPU and 16 CPU threads for geometry. Search baselines use one CPU thread per scenario. At 10~s, independent collision checks reject 5,568/9,218 state-lattice attempts. Three tight-set state-lattice crashes count as failures but lack recorded times (4,094/4,097 timed). Expert time includes fresh full-map one-to-all goal-field construction and the fixed-heading path query. RS-MoE averages per-policy medians (time, length, reverse share) and means (direction changes). Cost change is $100(m_{\text{RS-MoE}}/m_{\text{comparator}}-1)$ for pooled medians $m$ of costs divided by each scenario's expert motion cost. Negative changes favor RS-MoE.
\end{table*}

On the fixed-radius benchmark, RS-MoE achieves 99.99\% mean
success across the three policies on 50,000 scenarios
(49,994--49,997 solved), compared with 92.44\% for Hybrid A*
at 10~s. Its paired path-cost change, computed without expert
normalization, is $-4.80\%$ (95\% CI [$-5.06\%$, $-4.58\%$]).
All RS-MoE failures on both benchmarks reach the decision limit:
12--22 held-out and 3--6 fixed-radius scenarios per policy.

To train HOPE~\cite{Jiang2025HOPEAR}, we scale scenarios from
the training maps to its fixed turning radius and use a 0.15~m
square collision footprint. HOPE visits 803 of 1,024 available
scenarios over 218,283 updates (15.1~h on an RTX A4000).
On 128 scenarios per development set (general, tight, and narrow),
the final checkpoint achieves 196/384 collision-verified arrivals
(51.04\%) under HOPE's 95\% goal-box overlap criterion.
After each rollout, we check the path of the rear-axle center for
collisions. The strict
endpoint check yields zero successes. HOPE's median CPU rollout
time is 40.59~s across all
attempts (Xeon Gold 6230R), including simulation and trace recording.
Three RS-MoE reference policies trained from one DAgger checkpoint
with different PPO seeds achieve 384/384, 383/384 and 384/384 strict
endpoint successes.

\subsection{Action Representation and Expert Routing}
\label{sec:representation_routing}

On the development sets, we compare coarse-to-fine bins with a flat
categorical distribution over the same 1,024 magnitude levels.
Magnitude-head parameter counts differ by less than 1.5\%.
Both are tested with the median of the full magnitude distribution or
successive coarse-bin and conditional fine-bin medians. For flat prediction,
coarse probabilities are sums over 32-level groups, and fine conditionals
are normalized probabilities within the selected group. Under both rules,
flat prediction raises narrow-set success by 1.18--1.23 percentage points,
while the path-cost comparison does not establish a clear advantage
for either representation.

Three continuous logistic-normal variants use maneuver-conditioned
straight/turn experts or a shared head with or without explicit maneuver
input. The straight/turn-expert variant did not outperform coarse-to-fine
prediction after DAgger, so it was not continued to PPO.
Coarse-to-fine policies achieve lower path costs after DAgger and against
both shared-head variants after 600 PPO updates, although training losses
and head capacities differ. Expert routing has no established advantage
over a shared magnitude head.

\subsection{Training Stages}
\label{sec:training_stages}

We compare PPO-only with default and tuned settings, BC+PPO,
and BC+DAgger+PPO. Each recipe uses three PPO seeds from a fixed
actor initialization. Both BC+PPO and BC+DAgger+PPO use a pretrained
critic and a KL penalty relative to their respective starting actors.
The PPO-only recipes use a newly initialized critic and zero KL weight.
Both imitation-initialized policies exceed
95\% development success at the first periodic PPO evaluation
(update 25), whereas both PPO-only variants first exceed it
at update 75. After 600 updates, adding DAgger to BC+PPO
reduces paired path cost by 1.00--2.23\%, while narrow-set
success is 0.54 percentage points lower.

\subsection{Generalization}
\label{sec:generalization}

Under the decision limits in Section~\ref{sec:closed_loop_evaluation},
each RS-MoE policy used in the held-out comparison solves all 1,024
unseen-family and all 1,024 larger-world scenarios without retraining.
On finer-grid maps, their mean success is 99.87\% (1,023--1,025 of 1,025
scenarios per policy).

The three policies average 99.73\% success on 5,280 clean and 99.91\%
on 3,938 corrupted held-out test scenarios (9,218 total). Mean success by type is
99.90\% for salt-and-pepper corruption (2,089 scenarios),
99.95\% for blur (646), 100\% for obstacle growth (153), 99.64\% for
obstacle shrinkage (278), and 99.96\% for rectangular patches (772).
On narrow obstacle-shrinkage scenarios, the policies solve 9/11, 11/11,
and 11/11 cases. Planning and collision checks use the same supplied
occupancy maps. The groups differ in maps and scenarios, so these
rates do not isolate corruption effects.

\section{Discussion and Limitations}
\label{sec:limitations}

	The benchmark results support direct selection of one complete Reeds--Shepp
	primitive per decision as an effective basis for long-horizon closed-loop
	planning. Each decision fixes one open-loop motion segment. After execution,
	the next observation is constructed at the primitive's endpoint, closing feedback at
	the primitive boundary.

Flat categorical prediction and a
shared magnitude head remain viable alternatives in the tested settings.
Under the tested training configurations, coarse-to-fine policies
achieve lower path costs than the continuous policies.
BC+PPO and BC+DAgger+PPO exceed 95\% development success after fewer PPO
updates than the default and tuned PPO-only recipes. Adding DAgger to
BC+PPO lowers paired path cost. Thus,
the network architecture and training stages can be selected for the desired
success--cost tradeoff while retaining the same geometric execution model.

The evaluation assumes a known static occupancy map and a point robot
following the Reeds--Shepp kinematic model. The policy input includes three
footprint parameters, fixed to zero here. Future work will address finite vehicle footprints and explore
continuous-curvature planning and learning with a similarly structured policy. The experiments are simulation-based and assess
planning at primitive boundaries rather than continuous tracking under actuator
dynamics.

\section{Conclusion}
\label{sec:conclusion}

RS-MoE integrates learned maneuver and magnitude selection with
Reeds--Shepp decoding and geometric masking. The policy combines
global guidance with local clearance to select one kinematically
admissible, collision-free primitive at each decision. BC and
DAgger provide supervised training, and PPO refines the policy
through closed-loop interaction. Across three independently trained
policies, mean success is 99.80\% on the 9,218 held-out test scenarios
and 99.99\% on the separate 50,000-scenario fixed-radius benchmark.
The same policies also transfer to the tested unseen-family,
larger-world and finer-grid maps without retraining. These results
support learned nonholonomic planning through an explicit geometric
action interface.

\end{document}